\documentclass[runningheads]{llncs}
\usepackage{eccv}
\usepackage{eccvabbrv}
\usepackage{graphicx,booktabs,makecell}

\newcommand{\reffig}[1]{Figure~\ref{fig:#1}}

\newcommand{\refapp}[1]{\ref{sec:#1}}
\newcommand{\reftbl}[1]{Table~\ref{tab:#1}}

\newcommand{\ignorethis}[1]{}

\makeatletter
\DeclareRobustCommand\onedot{\futurelet\@let@token\@onedot}
\def\@onedot{\ifx\@let@token.\else.\null\fi\xspace}

\makeatother

\usepackage[hidelinks]{hyperref}
\hypersetup{
  pdftitle={Keeping the Image in Focus: Mitigating Visual Forgetting in LVLMs with Floating Visual Position Embeddings},
  pdfauthor={Zixian Guo, Yuqian Chen, Chun-Mei Feng, Zhilong Ji, Jinfeng Bai, Lei Zhang, Wangmeng Zuo}
}

\begin{document}
\title{Keeping the Image in Focus: Mitigating Visual Forgetting in LVLMs with Floating Visual Position Embeddings}
\titlerunning{Keeping the Image in Focus}
\author{Zixian Guo\inst{1,2} \and
Yuqian Chen\inst{1} \and
Chun-Mei Feng\inst{3} \and
Zhilong Ji\inst{4} \and
Jinfeng Bai\inst{4} \and
Lei~Zhang\inst{2} \and
Wangmeng Zuo\inst{1}}
\authorrunning{Z. Guo et al.}
\institute{%
  \mbox{\inst{1}\,Harbin Institute of Technology \quad
        \inst{2}\,The Hong Kong Polytechnic University}\\[2pt]
  \mbox{\inst{3}\,University College Dublin \quad
        \inst{4}\,Tomorrow Advancing Life}}
\maketitle
\pagestyle{titlepage} 

\begin{abstract}

Chain-of-Thought reasoning has become a ubiquitous strategy for improving the performance of Large Language Models (LLMs) on complex tasks. However, its influence on Vision-Language Models (VLMs) is inconsistent across tasks, as long linguistic reasoning can deviate from the input visual information, potentially leading to hallucinations.
We examine how the positions assigned to visual tokens affect grounding during generation.
Since visual tokens are typically placed at the sequence prefix, autoregressive decoding gradually distances them from the generation step, which can weaken visual grounding and increase reliance on language priors.
To this end, we introduce Floating Visual Position Embeddings (FVPE), which dynamically realigns the positions of visual tokens at each decoding step, keeping their distance from the current query fixed.
Crucially, FVPE is a simple yet effective inference-time strategy that requires no training and can be used as a plug-and-play enhancement.
Extensive experiments demonstrate that FVPE achieves a marked reduction in visual hallucinations and notable improvements on visual-language reasoning benchmarks that require long, visually faithful textual outputs.
We made our method compatible with common inference frameworks, such as transformers and VLLM, and the code will be made publicly available.

\end{abstract}

\begin{figure*}[!t]
\centering
\includegraphics[width=1.0\linewidth]{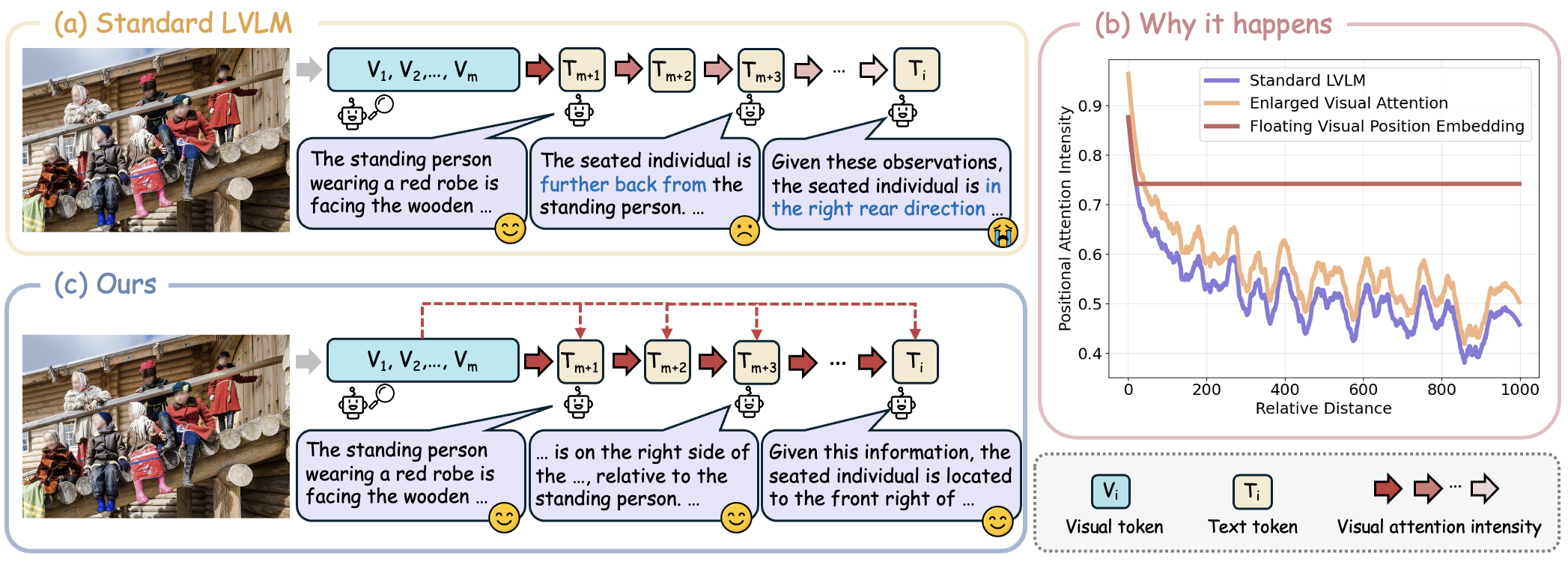}

\caption{\textbf{Visual hallucination in LVLMs and how FVPE mitigates it. }
(a) In standard LVLMs, visual tokens fixed at the sequence prefix \textit{lose influence} over decoding process, yielding hallucinated outputs.
(b) Increasing positional distance leads LVLMs to \textit{forget visual information}, even when early visual attention is amplified~\cite{pai}. 
(c) FVPE dynamically \textit{repositions} visual tokens near the current decoding position to maintain stable visual attention.
}

\label{fig:intro}
\end{figure*}

\section{Introduction}
\label{sec:intro}

The ability to perform step-by-step reasoning to solve complex problems has become the defining characteristic of advanced AI systems. In Large Language Models (LLMs), this capability is readily accessible through simple prompts like "Let's think step by step", leading to significant performance gains across a wide array of tasks~\cite{sbs}.
The Chain-of-Thought (CoT) method can also be applied to Vision-Language Models, where reasoning must bridge the gap between visual perception and linguistic semantics. Recent developments in Large Vision Language Models (LVLMs), such as LLaVA~\cite{llava,llava1.5}, QwenVL~\cite{qwen3vl,qwen2vl}, and GPT-4V~\cite{gpt4v}, have demonstrated significant capabilities for addressing complex and challenging visual-language tasks, achieving remarkable performance in multimodal understanding and generation.
However, a critical and persistent challenge that undermines the reliability of LVLMs in CoT generation is visual hallucination~\cite{choongVidHalBenchmarkingTemporal2025,mmhal,yangNulluMitigatingObject, seeing, lookagain}, which means that their outputs drift away from the visual inputs and produce contents that contradict visual facts, such as hallucinating nonexistent objects or misreporting colors and spatial relations, as illustrated in \reffig{intro} (a). This limits the reliability of LVLMs in solving more complex VL problems and poses a significant obstacle to their practical deployment in safety-critical applications, such as medical image analysis and autonomous driving.

Why does the CoT technique demonstrate strong effectiveness in text modality, yet fail to generalize reliably to VL domain (see \reftbl{fvpe_pilot})?
Recent studies~\cite{pai,tvc,modalimbalance} suggest that LVLMs exhibit modality imbalance and demonstrate a bias termed ``text inertia", where the models tend to rely predominantly on text tokens over visual tokens in the context during generation.
This may stem from the fundamental architecture of LVLMs, in which visual features are projected into a powerful LLM backbone that possesses exceptionally strong language priors. The inherent imbalance in scale between the visual and language modules predisposes the model to prioritize language probability over focusing on visual evidence.
To mitigate this issue, prior work has attempted to reinforce the attention of visual tokens. For example, IBD~\cite{ibd} and VCD~\cite{vcd} suppress language priors through contrastive decoding, while PAI~\cite{pai} directly increases the attention weight assigned to visual tokens.
Although these methods can mitigate hallucinations to some extent, their forced emphasis on visual tokens often comes at the cost of undermining the model's original linguistic capabilities, and they tend to be unstable throughout long-term generation.

\begin{table}[!t]
    \centering
    \setlength{\tabcolsep}{4pt}
    \caption{Comparison between prompting model to answer directly or conduct CoT.}

    \resizebox{0.82\linewidth}{!}
    {
    \begin{tabular}{lccccc}
    \hline
        Model & Dataset & Direct Answer & \makecell[c]{CoT Answer \\ (\% thinking wrong)}  & \makecell[c]{CoT Answer \\ (+ Ours FVPE)}  \\ \hline
        Qwen2.5VL-7B & MMBench & 77.6 & 77.3 (2.6) & \textbf{78.5} \\
        Qwen3VL-8B & MMBench & 83.8 & \textbf{84.7} (1.1) & 84.3 \\ \hline
        Qwen2.5VL-7B & MMVP & 39.1 & 37.5 (3.5) & \textbf{39.8} \\
        Qwen3VL-8B & MMVP & \textbf{45.5} & 44.2 (2.3) & 45.2 \\ \hline
        Qwen2.5VL-7B & POPE & \textbf{88.7} & 87.6 (1.7) & 88.4 \\
        Qwen3VL-8B & POPE & 91.4 & 91.0 (0.9) & \textbf{92.3} \\ \hline
    \end{tabular}
    }

    \label{tab:fvpe_pilot}
\end{table}

We study how multimodal position embeddings (PE) affect attention to visual evidence during decoding.
In LLMs, text tokens conventionally rely on sequential PE to represent word order.
In LVLMs, visual features are integrated into the text sequence and assigned with serialized position indices.
During autoregressive decoding, newly generated text tokens are continuously appended to the tail of the sequence, each acquiring a progressively larger position index, while visual tokens remain fixed at the front of the sequence.
As the distance between them \textit{increases}, the inherent recency bias of PE progressively \textit{weakens} the attention weights assigned to visual tokens.
We visualized the decay of attention intensity caused by inherent recency as position distance grows in \reffig{intro} (b).
Even explicitly amplifying the attention score to strengthen visual tokens, this enhancement will still diminish as the positional gap widens, as shown by the declining curve labeled ``\textit{enlarged visual attention}''.
Consequently, the model may gradually shift toward language priors during long-form generation.
The recency bias of PE is useful for models in capturing word order. However, it progressively weakens VLMs' perception of visual tokens, which is unreasonable, as visual and textual tokens usually do not require a rigid semantic order. For example, the common behavior of humans involves continuously referencing the image when describing it.

To this end, we introduce Floating Visual Position Embeddings (FVPE). As shown in \reffig{intro} (c), the core idea is to \textit{dynamically realign the position embeddings of visual tokens}, thereby maintaining their proximity to the current token being predicted. The positional gap between the query and each visual token then stays fixed as generation proceeds.
Crucially, this adjustment is designed to preserve the spatial structure of the visual tokens and the position coherence of the text sequence, as detailed in \refapp{app_positions}.
This makes FVPE a simple yet effective inference-time strategy that requires no retraining.
As a plug-and-play enhancement, FVPE seamlessly integrates with the KV-cache mechanisms of commonly used inference frameworks.

The primary contributions of this work are threefold:
\begin{itemize}

\setlength{\itemsep}{0pt}
\setlength{\parsep}{0pt}
\setlength{\parskip}{0pt}
    \item We identify the recency bias of positional embedding in LVLMs as a key factor that leads to the decay of visual condition, particularly in long-form generation.
    \item We propose FVPE, a novel, training-free, and computationally negligible

    inference strategy that dynamically adjusts visual token positions to ensure persistent visual grounding in autoregressive generation.
    \item We demonstrate through extensive experiments that FVPE markedly reduces visual hallucinations and improves performance on benchmarks demanding high-fidelity, visually-grounded textual outputs.
\end{itemize}

\section{Related Work}
\label{sec:related}

\subsection{Large Vision-Language Models}

Large Vision-Language Models (LVLMs) have achieved significant development in multimodal comprehension and generation by combining powerful vision encoders with Large Language Models (LLMs). Early frameworks~\cite{flamingo,instructblip} established a widely adopted architecture wherein a vision transformer is connected to a frozen LLM via lightweight trainable interfaces, typically constructed with Multi-Layer Perceptron or a set of learnable query tokens. This design effectively aligns visual representations with the textual embedding space of the LLM and leverages knowledge from pre-trained unimodal models. Subsequent LVLMs, including LLaVA~\cite{llava,llava1.5}, InternVL~\cite{internvl,internvl35}, Qwen-VL~\cite{qwen3vl,qwen2vl}, etc., have further refined this paradigm, scaling both architectural components and training data to achieve more advanced instruction-following and visual understanding capabilities.
Concurrently, close-sourced models like GPT-4~\cite{gpt4v} and Gemini~\cite{gemini} have set new state-of-the-art performance, showcasing unprecedented abilities in multimodal understanding and complex reasoning.

Despite LVLMs demonstrating remarkable proficiency across tasks such as visual question answering and detailed image captioning, a fundamental limitation persists: visual hallucination, a phenomenon in which LVLMs generate fluent, contextually coherent sentences that is factually inconsistent with the input image. This issue not only undermines the trustworthiness of model outputs but also poses significant challenges for real-world deployment.

\subsection{Mitigation of LVLMs Hallucination}

Prominent hypotheses for the cause of the visual hallucination phenomenon are modality imbalance~\cite{seeing} and ``text inertia"~\cite{pai}, which suggests that the VLM tends to over-rely on the vast parametric knowledge embedded in the LLM backbone.
This over-reliance biases the model toward the surrounding textual context, leading it to generate outputs guided predominantly by strong language priors, thereby overriding the relatively weaker conditioning signals derived from visual tokens.
In response, various mitigation strategies have been developed, primarily focusing on post-hoc interventions at inference time. A line of work employs contrastive decoding~\cite{huoSelfIntrospectiveDecodingAlleviating2025,vcd,ibd}, which operates by contrasting the output distributions of the base LVLM with an image-biased variant, penalizing tokens that are likely under the model's text-only priors and promoting those grounded in visual evidence. The shortcoming of contrastive decoding is that it doubles the computational overhead of inference.
Another class of methods directly manipulates the attention mechanism. For example, PAI~\cite{pai} proposes amplifying the attention scores of visual tokens to ensure they receive greater attention weight during generation. These training-free techniques have demonstrated success in mitigating hallucinations in specific settings. However, the method requires careful tuning of amplification hyperparameters, and their forced emphasis on visual tokens inevitably causes instability, which may undermine the model's original linguistic capabilities.
Other approaches, such as TVC~\cite{tvc}, reaffirm the image input after specific inference steps to reactivate the visual contents at self-reflection intervals. However, the method requires fine-tuning the entire model and only applies to reasoning tasks.
FVPE adjusts the rotary positions of cached visual keys during decoding and requires no additional parameters or training.

\subsection{Position Embeddings of LVLMs}

The Transformer~\cite{transformer} architecture is permutation-invariant. To model sequential relations in data, an explicit mechanism for encoding token order is required, known as Positional Embedding (PE).
The current generation of powerful LLMs and LVLMs predominantly relies on Rotary Positional Embedding (RoPE)~\cite{rope}. RoPE encodes positional information by rotating the key and query embeddings in the attention mechanism according to a set of sinusoidal vectors derived from their absolute positions. This design has proven highly effective at capturing relative positional relationships and exhibits superior extrapolation capabilities for long sequences, making it the de facto standard.
Language inputs are inherently sequential, allowing for seamless application of one-dimensional positional encoding in LLMs. For LVLMs, directly applying the same one-dimensional sequential position indices to visual features may distort the representation of spatial structures in images or spatiotemporal relationships in videos. To address this, recent studies have introduced several approaches to improve position embeddings in vision-language models. For instance, Multimodal RoPE~\cite{qwen25vl} models spatiotemporal relations among visual tokens, while shared visual position mechanism~\cite{mplugowl3} assigns a unified position for the visual content by inserting a single visual proxy token into the text embedding sequence. More recently, Interleaved-MRoPE~\cite{qwen3vl, revisitPE} has been proposed to ensure full frequency utilization for capturing the spatial and temporal structure of visual inputs.

Nonetheless, according to these methods, the visual tokens and text tokens are assumed to have fixed positions and follow a strict sequential order in the input. Although this offers a straightforward way of integrating visual features into the sequential modeling framework, the research community has not critically examined its potential effect on the model's capacity to sustain a persistent connection to visual inputs during extended autoregressive generation. Due to the recency bias of position embedding, as shown in ~\reffig{intro} (b), the condition on visual tokens gradually weakens as the distance between visual token positions and the current query token position grows during the continuous decoding process. This contrasts with human behavior, where visual contents are continuously referenced throughout the narrative process.

\section{Method}
\label{sec:method}

Our proposed method, termed Floating Visual Position Embeddings (FVPE), is an inference-time strategy that enhances visually grounded generation in LVLMs by dynamically managing the position embeddings of visual tokens.
The remainder of this section is structured as follows: We begin with a preliminary overview of the autoregressive decoding mechanism in LVLMs and analyze the design patterns of positional embeddings adopted by popular LVLM architectures.
Subsequently, we present the core concept and mathematical formulation of FVPE. Finally, we detail an efficient implementation of FVPE that integrates seamlessly into existing inference frameworks equipped with KV-cache management, thereby ensuring the practicality of our method.

\subsection{Preliminaries}
\label{sec:preliminaries}

A standard LVLM processes a token sequence composed of visual features and text embeddings. Initially, an input image is processed by a vision encoder, yielding a sequence of visual feature vectors, denoted as $\mathbf{V} = \{V_1, V_2, ..., V_{m}\}$, where $m$ is the number of visual tokens. This sequence is combined to the prompt token embeddings $\mathbf{T} = \{T_{m+1}, T_{m+2}, ..., T_{i}\}$, forming a combined input embedding sequence $\mathbf{S} = [\mathbf{V}, \mathbf{T}]$.
During autoregressive generation, the model predicts the next token $T_{i+1}$ based on all preceding tokens $\mathbf{S}_{1:i} = \{V_1, V_2, ..., V_{m}, T_{m+1}, T_{m+2}, ..., T_{i}\}$.

In each layer of the Transformer-based~\cite{transformer} decoder, the model computes Key and Value projections of $\mathbf{S}_{1:i}$ and Query projection of $T_i$. Then, the attention mechanism is calculated as:
\begin{equation}
\begin{aligned}
    \text{Attn}(Q^{\ell}, K^{\ell}, V^{\ell}) = \text{softmax}\left( \frac{\theta(Q^{\ell}) \cdot \theta(K^{\ell})^T}{\sqrt{d}} \right) \cdot V^{\ell}
\end{aligned}
\end{equation}
where $\ell$ denotes the layer index, $T_i^{\ell}$ denotes the output of the attention module before projection and LayerNorm layer, and $d$ denotes the dimension of the embeddings.
Given the order-agnostic nature of attention computation in Transformer~\cite{transformer}, positional embedding $\theta(\cdot)$ is introduced to handle order-dependent linguistic grammar and spatial location awareness. Among various approaches, Rotary Position Embedding (RoPE)~\cite{rope} has become the most widely adopted method due to its superior extrapolation capabilities. In typical LVLMs, sequential position indices are assigned to the multimodal token sequence, and the corresponding position embeddings are derived from these indices. Nonetheless, the models typically assign fixed positions to visual tokens near the beginning of the sequence.
As the text sequence extends, the positional index assigned to each newly generated token increases correspondingly. This results in a continuously widening positional gap between the latest tokens and the static visual tokens located at the beginning.

\begin{figure}[!t]
\centering
\includegraphics[width=0.67\linewidth]{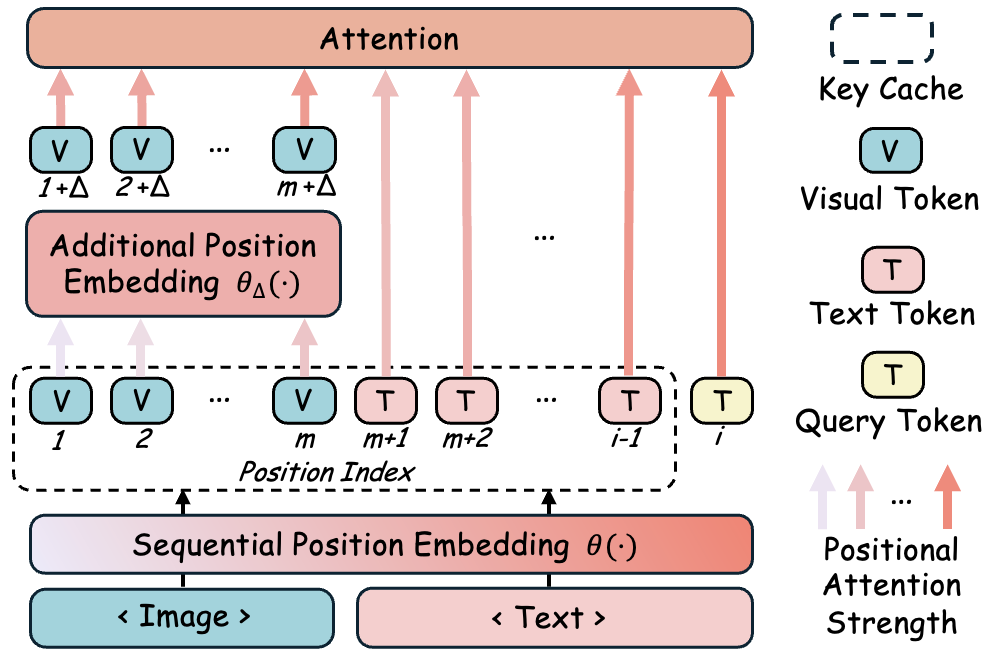}

\caption{Illustration of Floating Visual Position Embeddings (FVPE). At inference time, FVPE introduces a position shift $\Delta$ to the position embeddings assigned to the visual tokens stored in Key-cache, which in turn affects the computation of attention scores for the query.}

\label{fig:method}
\end{figure}

Current positional embedding designs, such as RoPE~\cite{rope}, inherently exhibit a recency bias, as illustrated in \reffig{intro} (b), which shows the attention intensity between embeddings across different positional intervals. This positional effect can reduce attention to distant visual tokens. This problem becomes particularly severe in long-context settings involving thousands of tokens, such as high-resolution visual inputs paired with extended reasoning outputs.
As shown in \reftbl{fvpe_pilot}, prompting the model to think longer results in unstable effects on the performance.

\subsection{Floating Visual Position Embeddings}
\label{sec:fvpe}

To mitigate the progressive degradation of visual conditioning, we propose Floating Visual Position Embeddings (FVPE). The key idea is to dynamically realign the positions of visual tokens at each decoding step, thereby maintaining their positional proximity to the token being generated at that moment. The method is illustrated in \reffig{method}.

Formally, at each generation step $i$, the model predicts the next token based on the current context, which consists of a sequence of visual and textual tokens. In conventional LVLMs, position indices are assigned in a strictly increasing order. Assuming the visual tokens occupy positions from $1$ to $m$, the text tokens are assigned positions starting from $m + 1$ up to the current step $i$.

At inference time, FVPE introduces a modification to the positional assigned to the visual tokens, which in turn affects the computation of attention scores for the query corresponding to the next candidate token at position $i$. Rather than retaining the visual tokens' original fixed positions from $1$ to $m$, FVPE adds a position offset $\Delta$ to the visual tokens. As a result, the effective position indices for the visual tokens become ${1 + \Delta, 2 + \Delta, \dots, m + \Delta}$. Meanwhile, the text tokens retain their original positions, ${m + 1, m + 2, \dots, i}$, to preserve linguistic coherence between the contextual text span $\mathbf{S}_{m + 1: i - 1}$ and the query token $T_i$.
To determine the magnitude of the positional offset, we constrain the position of the last visual token $m + \Delta$ to remain less than the current decoding position $i$ by a margin $\gamma$, which is treated as a hyperparameter.

After this adjustment, although the variables remain stored in the same hardware location, the applied positional encoding has been modified. Consequently, from the perspective of the model's attention mechanism, the image tokens effectively function as more relevant, recently introduced information.
By ``floating" the visual tokens, the positional distance between the query corresponding to the newly generated token and the block of visual tokens remains consistently small and constant, irrespective of the length of the generated text. This design ensures that the attention mechanism continues to assign adequate weight to the visual evidence, thereby maintaining visual fidelity throughout the generation process. The adjustment requires no retraining or fine-tuning.

\subsection{Efficient Implementation with KV-cache}
\label{sec:implementation}

A naive implementation of FVPE would necessitate recomputing positional embeddings for all visual tokens based on the adjusted positions. However, leveraging the fact that modern inference frameworks commonly employ KV-caching to accelerate generation, we implement FVPE efficiently by selectively modifying the existing visual context vectors stored in the KV-cache.

In the KV-cache, both Key $\theta(K^{\ell})$ (after positional embedding) and Value $V^{\ell}$ vectors for all previously processed tokens are stored. At each decoding step $i$, the model computes attention scores between the query from token $T_i$ and all cached keys. To adjust the positional information of the visual key vectors, we exploit mathematical properties of Rotary Position Embedding~\cite{rope}, which operates by rotating query and key vectors in the embedding space by an angle proportional to their absolute positions. As a result, the attention score derived from the dot product of these vectors becomes dependent on their relative positional distance. The composability property of rotations enables a rotation by $\angle_{\text{new}}$ degree to be achieved by applying an additional rotation $\angle_{\text{add}}$ to a vector already rotated by $\angle_{\text{old}}$, i.e. $\theta_{\text{new}}(K^{\ell}) = \theta_{\text{add}}(\theta_{\text{old}}(K^{\ell}))$ when $\angle_{\text{new}} = \angle_{\text{old}} + \angle_{\text{add}}$.

Our efficient FVPE implementation capitalizes on this insight. At each generation step $i$, rather than recomputing visual tokens and their positional embeddings from scratch, we retrieve the originally cached visual key vectors $K^{\ell}_{visual}$ and apply an additional position embedding $\theta_{\Delta}(\cdot)$ to shift the original position of visual tokens, from $1$ to $m$, to new effective position, from $1 + \Delta$ to $m + \Delta$.
Calculating position embedding for the cached visual key vectors involves only two element-wise multiplication operations, which can be executed efficiently on modern GPUs. Note that at each generation step, the model inherently requires computing the position embeddings for the next query token. The computation overhead of position embeddings is negligible compared to the overall computation cost of the model.

This transformation is applied swiftly on-the-fly to the cached keys immediately before attention computation, introducing minimal computational overhead. Such a design ensures that FVPE remains compatible with highly optimized inference frameworks such as \texttt{transformers} and \texttt{vLLM}, allowing it to be seamlessly integrated as an efficient plug-and-play module for improving generation fidelity.

\begin{figure}[!t]
\centering
\includegraphics[width=1.0\linewidth]{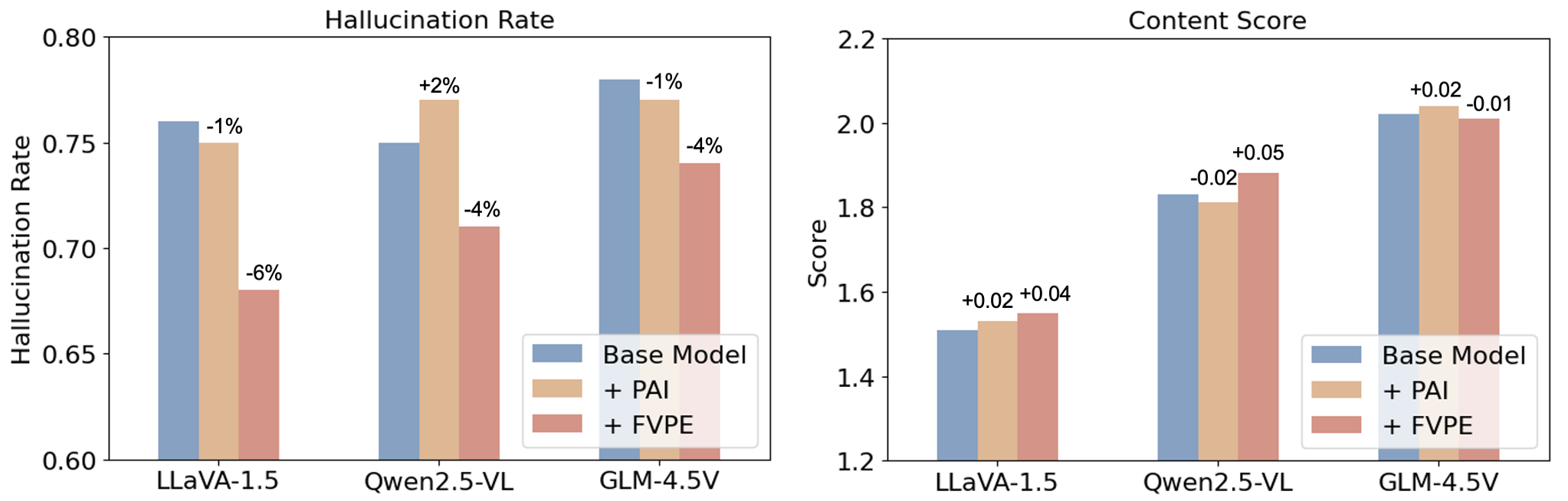}

\caption{Comparison of hallucination rates and content scores across different methods on MMHal-Bench.}

\label{fig:mmhal}
\end{figure}

\begin{table}[t]
    \centering\small
    \setlength{\tabcolsep}{4pt}
    \caption{
    Quality of the reasoning steps and reflections in CoT on MME-CoT.
    }

    \resizebox{0.5\linewidth}{!}
    {\begin{tabular}{l ccc}
    \toprule
    Methods & Precision & Recall & Reflection  \\
    \midrule
    Qwen2.5-VL-7B & 0.7150 & \textbf{0.3762} & 0.4115 \\
    + FVPE & \textbf{0.7169} & 0.3747 & \textbf{0.4933} \\
    \bottomrule
    \end{tabular}}

    \label{tab:mmecot}
\end{table}

\begin{table*}[t]
    \centering\small
    \setlength{\tabcolsep}{3pt}
    \caption{
    Results of compared methods on long-form vision-language reasoning datasets.
    }

    \resizebox{1.0\textwidth}{!}
    {\begin{tabular}{l ccccccccccc}
    \toprule
    & & \multicolumn{6}{c}{MathVerse~\cite{mathverse}} & \\
    \cmidrule(lr){4-9}
    Methods & {MathVista~\cite{mathvista}} & MMStar~\cite{mmstar} & Text Dominant & Text Lite & Vision Intensive & Vision Dominant & Vision Only & \textbf{Avg.} \\
    \midrule

    Qwen2VL-7B~\cite{qwen2vl} & 60.9 & 60.7 & 44.3 & \textbf{41.6} & 38.0 & 37.1 & 34.6 & 39.1 \\
    Qwen2VL-7B + FVPE \textbf{(Ours)} & \textbf{62.1} & \textbf{61.4} & \textbf{44.5} & 41.3 & \textbf{38.8} & \textbf{37.9} & \textbf{35.6} & \textbf{41.2} \\
    Qwen2VL-72B~\cite{qwen2vl} & 69.7 & 68.3 & \textbf{64.5} & 57.1 & 51.0 & 54.3 & 51.8 & 55.7 \\

    Qwen2VL-72B + FVPE \textbf{(Ours)} & \textbf{70.3} & \textbf{68.9} & 64.2 & \textbf{57.8} & \textbf{51.5} & \textbf{54.6} & \textbf{52.1} & \textbf{56.5} \\

    \hline

    Qwen2.5VL-7B~\cite{qwen25vl} & 68.2 & 63.9 & 64.8 & 63.2 & \textbf{59.0} & 55.7 & \textbf{48.2} & 58.2 \\
    Qwen2.5VL-7B + FVPE \textbf{(Ours)} & \textbf{69.7} & \textbf{65.8} & \textbf{67.4} & \textbf{65.8} & 58.3 & \textbf{58.5} & 47.4 & \textbf{59.6} \\

    \hline

    Qwen3VL30B-A3B~\cite{qwen3vl} & 79.1 & 71.7 & \textbf{77.9} & 74.1 & 69.4 & 64.2 & 56.3 & 68.7 \\
    Qwen3VL30B-A3B + FVPE \textbf{(Ours)} & \textbf{80.8} & \textbf{72.2} & 76.5 & \textbf{74.6} & \textbf{70.2} & \textbf{66.9} & \textbf{57.5} & \textbf{69.8} \\

    \bottomrule
    \end{tabular}}

    \label{tab:reasoning}
\end{table*}

\section{Experiment}
\label{sec:exp}

To assess the effectiveness of our proposed Floating Visual Position Embeddings, we conduct an extensive series of experiments aimed at evaluating the impact on modern vision-language models. Our experimental framework is structured to address three principal research questions: (1) Does FVPE effectively improve visual fidelity in generated outputs and reduce visual hallucinations? (2) Does it enhance performance on visual-language understanding and reasoning tasks that require continuous visual grounding? (3) How does it perform on specialized tasks that involve fine-grained visual search within high-resolution images? We integrate our plug-and-play FVPE approach into several open-source LVLM baselines, such as LLaVA~\cite{llava1.5}, QwenVL~\cite{qwen25vl,qwen3vl}, and GLM-4.5V~\cite{glm4v}. All evaluations are performed under a zero-shot, inference-only setting. Additionally, we conduct ablation studies to examine the sensitivity of the components of FVPE.

\subsection{Mitigating Hallucination}
\label{sec:hallucination}

FVPE is designed to enhance the condition of visual inputs during inference, thereby strengthening the alignment between generated text and visual information, thus reducing the production of irrelevant hallucination contents. To conduct a comprehensive evaluation of visual hallucinations and visual fidelity, we adopt three benchmarks, POPE~\cite{pope}, MMHal-Bench~\cite{mmhal}, and MME-CoT~\cite{mmecot}.

MMHal-Bench~\cite{mmhal} is a challenging benchmark designed to detect subtle object-level hallucinations. It comprises 96 image--question pairs spanning eight categories, such as adversarial objects, spatial relations, and holistic descriptions. Unlike existence-based evaluations, MMHal-Bench incorporates logical reasoning into its question design. It employs GPT-4o~\cite{gpt4o} to score model-generated answers and compute hallucination rates against ground-truth references, thereby assessing overall output quality.
MME-CoT~\cite{mmecot} evaluates the quality of a model's Chain-of-Thought (CoT) reasoning process. This benchmark analyzes generated reasoning chains across six distinct visual reasoning scenarios. Its core method decomposes model outputs into individual reasoning steps, each evaluated by GPT-4o for correctness and faithfulness relative to reference reasoning chains and visual inputs. The strong reasoning abilities of modern LLMs and LVLMs are largely attributed to their capacity to reflect on and verify prior conclusions within CoT. Accordingly, MME-CoT further assesses the validity of such reflection steps and identifies ineffective reflections that may impede inference speed without improving final results.

As shown in \reftbl{fvpe_pilot}, \reffig{mmhal}, experimental evaluations on POPE and MMHal-Bench indicate that models enhanced with FVPE exhibit a marked reduction in hallucination rates and an overall improvement in output quality across various pretrained LVLMs. In comparison to the prior approach, PAI~\cite{pai}, our method achieves a lower hallucination rate while preserving a comparable content score. Although PAI explicitly amplifies the attention scores of visual tokens, it is highly sensitive to the scaling factor of this amplification and yields only marginal improvements. Appendix~\ref{sec:app_hallucination} compares FVPE with VCD and TVC and reports response perplexity.
Furthermore, on the MME-CoT benchmark, \reftbl{mmecot} indicates that integrating FVPE leads to substantial gains in reflection quality. This improvement suggests that FVPE enhances the model's ability to generate more useful backtracking behaviors through more effective review of visual tokens.

\subsection{Facilitating Visual-Language Understanding and Reasoning}

In vision-language reasoning tasks, LVLMs are often required to generate long, detailed step-by-step reasoning before arriving at the final answer. In such scenarios, the long decoding distance between the initial visual tokens and later predicted tokens can lead to a more pronounced decay in visual condition.
Our proposed method mitigates this issue by keeping visual tokens close to the currently predicting token, ensuring that visual information consistently contributes to the decoding process, regardless of the number of tokens generated.

To evaluate the effectiveness of FVPE, we conduct comprehensive experiments across several benchmarks that demand advanced visual reasoning capabilities. These include MMStar~\cite{mmstar}, with 1,500 multi-subject samples assessing diverse abilities; MathVista~\cite{mathvista}, comprising 6,141 examples requiring fine-grained visual understanding and compositional reasoning; and MathVerse~\cite{mathverse}, which contains 2,612 math problems with varying reliance on visual inputs. Reasoning accuracy is measured by rule-based parsing of the final answer from the full model output.

As summarized in \reftbl{reasoning}, the results demonstrate that FVPE achieves consistent accuracy gains in reasoning tasks, maintaining higher visual fidelity and stronger overall performance. This improvement suggests that by dynamically refreshing the positional relevance of visual context at each decoding step, FVPE enables the model to reason more effectively with visual information and produce more reliable and visually grounded reasoning paths.
\refapp{app_benchmarks} gives results for additional model families and models fine-tuned for long-form reasoning.

\begin{table*}[t]
    \centering\small
    \setlength{\tabcolsep}{3pt}
    \caption{
    Results of compared methods on visual search tasks on TreeBench~\cite{treebench}. The test domain with a small sample size (\# $\cdot$) may have a larger variance in results.
    }

    \resizebox{1.0\textwidth}{!}
    {\begin{tabular}{l ccccccccccc}
    \toprule
    & & \rotatebox{60}{\shortstack{Attributes \\ (\# 29)}} & \rotatebox{60}{\shortstack{Material \\ (\# 13)}} & \rotatebox{60}{\shortstack{Physics \\ (\# 23)}} & \rotatebox{60}{\shortstack{Retrieval \\ (\# 16)}} & \rotatebox{60}{\shortstack{OCR QA \\ (\# 68)}} & \rotatebox{60}{\shortstack{Perspective \\ (\# 85)}} & \rotatebox{60}{\shortstack{Ordering \\ (\# 57)}} & \rotatebox{60}{\shortstack{Occlusion \\ (\# 41)}} & \rotatebox{60}{\shortstack{Spatial \\ (\# 29)}} & \rotatebox{60}{\shortstack{Comparison \\ (\# 44)}} \\
    \cmidrule(lr){3-7}
    \cmidrule(lr){8-12}
    Methods & \textbf{Overall} & \multicolumn{5}{c}{Perception} & \multicolumn{5}{c}{Reasoning} \\
    \midrule
    \multicolumn{12}{c}{Answer with only high-resolution images.} \\
    \midrule
    Qwen2.5-VL-7B~\cite{qwen25vl} & 37.3 & 51.7 & 53.8 & 60.9 & 62.5 & 38.2 & 18.8 & 33.3 & 39.0 & 41.4 & 36.4 \\
    +FVPE & \textbf{39.0} & 58.6 & 46.2 & 65.2 & 62.5 & 51.5 & 11.8 & 22.8 & 39.0 & 44.8 & 52.3  \\
    \midrule
    \multicolumn{12}{c}{Answer with high-resolution images and corresponding region crops.} \\
    \midrule
    Qwen2.5-VL-7B~\cite{qwen25vl} & 40.7 & 55.2 & 61.5 & 56.5 & 81.2 & 57.4 & 15.3 & 29.8 & 43.9 & 48.3 & 31.8  \\
    +FVPE (region floating) & \textbf{41.9} & 55.2 & 46.2 & 60.9 & 62.5 & 50.0 & 20.0 & 24.6 & 56.1 & 51.7 & 47.7  \\

    \bottomrule
    \end{tabular}}

    \label{tab:treebench}
\end{table*}

\subsection{Visual Search Tasks}
\label{sec:search}

Recent approaches, such as Deepeyes~\cite{deepeyes}, TreeVGR~\cite{treebench}, and Mini-o3~\cite{minio3}, train LVLMs to answer questions by first localizing question-relevant regions in high-resolution input images, thereby forming an interleaved visual reasoning process. These detected regions are then cropped, encoded, and injected into the multimodal token sequence. We observe that in this procedure, the original image is processed at its original resolution, so re-encoding the cropped region can not introduce additional information. From the perspective of attention computation, the injection of region visual tokens is almost equivalent to relocating the original tokens corresponding to the localized region to the current position. This insight suggests that interleaved multimodal reasoning can be achieved directly by modifying the position embeddings of existing visual tokens.

We evaluate the proposed FVPE method on TreeBench~\cite{treebench} to measure its effectiveness in visual search tasks involving high-resolution images. TreeBench is designed to assess visual perception capabilities for identifying small targets in cluttered scenes, as well as visual reasoning proficiency. The benchmark comprises 405 challenging visual question-answering pairs, each accompanied by precise bounding box annotations that highlight regions relevant to the questions. These annotations facilitate the quantitative evaluation of correctness in interleaved multimodal reasoning chains, which incorporate spatial coordinates of the detected areas.

Experimental results are summarized in \reftbl{treebench}. In the first test setting, we let the LVLMs answer based on only the original high-resolution image. In the second setting, we combine the original high-resolution image and the question-related regions, provided by the benchmark, as multi-image input for the model. In this setting, we apply FVPE by floating the position embeddings only for the image tokens corresponding to the question-related regions.
The results demonstrate that FVPE substantially improves performance on visual search tasks, facilitating more accurate and robust visual scanning and enumeration. Moreover, when performing reasoning with target regions by selectively floating the visual tokens, we observe performance comparable to repeatedly feeding cropped image patches into the model. This suggests that, in essence, selectively adjusting the position encodings of relevant tokens can provide a more concise approach to achieving interleaved-modal CoT Reasoning.
\refapp{app_search} compares region-specific FVPE with crop re-input on two further benchmarks and reports TreeBench inference times.

\begin{table}[t]
    \centering\small
    \setlength{\tabcolsep}{2pt}
    \caption{
    Impact on spatial-temporal grounding.
    }

    \resizebox{0.88\linewidth}{!}
    {\begin{tabular}{l ccccc}
    \toprule 
    Methods & \multicolumn{2}{c}{RefCOCO$_{testA}$} & \multicolumn{2}{c}{RefCOCO$_{testB}$} & Charades-STA \\
    \midrule
    Qwen2.5VL7B & 92.66$_{Acc@0.5}$ & 86.58$_{Acc@0.7}$ & 85.30$_{Acc@0.5}$ & 76.02$_{Acc@0.7}$ & 50.88$_{mIoU}$ \\
    +FVPE & 92.66$_{Acc@0.5}$ & 86.73$_{Acc@0.7}$ & 85.30$_{Acc@0.5}$ & 75.89$_{Acc@0.7}$ & 50.69$_{mIoU}$ \\
    \bottomrule
    \end{tabular}}

    \label{tab:refcoco}
\end{table}

\subsection{Impact on Grounding Capabilities}
\label{sec:grounding}

Because FVPE adds the positional offset to the 3D RoPE index chunk of the entire visual token sequence block, the internal spatial-temporal structure of the visual input will be preserved. So, the model's localization capability is almost unaffected before and after the modification, as indicated by the referring object grounding on RefCOCO and temporal grounding on Charades-STA in \reftbl{refcoco}.

\subsection{Ablation Study}
\label{sec:ablation}

\begin{table}[t]
    \centering\small
    \setlength{\tabcolsep}{2pt}
    \caption{
    Ablation of the position aligning frequency of FVPE.
    }

    \resizebox{0.6\linewidth}{!}
    {\begin{tabular}{l ccccc}
    \toprule
    Freq. & /1 step & /5 step & /10 step & /15 step & /20 step  \\
    \midrule
    MathVista & \textbf{69.7} & 69.5 & 69.2 & 68.6 & 68.8 \\
    \bottomrule
    \end{tabular}}

    \label{tab:ab_freq}
\end{table}

\begin{table}[t]
    \centering\small
    \setlength{\tabcolsep}{4pt}
    \caption{
    Ablation of the margin distance between visual tokens and the query token.
    }

    \resizebox{0.47\linewidth}{!}
    {\begin{tabular}{l ccccc}
    \toprule
    $\gamma$ & 1 & 5 & 10 & 15 & 20 \\
    \midrule
    MathVista & 67.8 & \textbf{69.7} & 69.2 & 68.8 & 68.3 \\
    \bottomrule
    \end{tabular}}

    \label{tab:ab_gap}
\end{table}

\subsubsection{Impact of Position Realignment Strategy}
The operation of FVPE involves dynamically adjusting the position of visual tokens. Here, we examine how the frequency or pace of position embedding adjustments affects performance. We also explore the proper margin distance $\gamma$ between visual tokens and the current token position. We use Qwen2.5-VL-7B as the base model in the ablation experiments.

\begin{figure}[!t]
\centering
\includegraphics[width=0.65\linewidth]{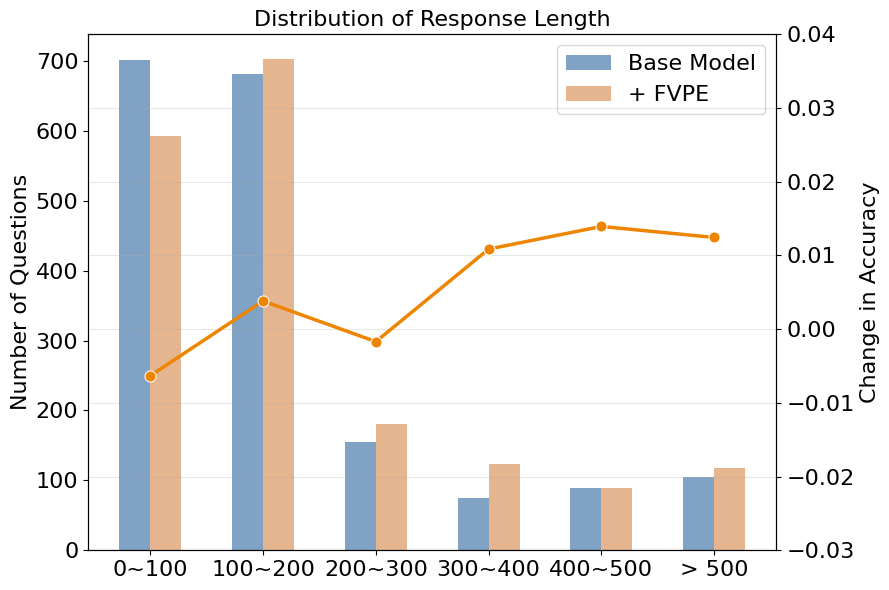}

\caption{Distribution of the response token length of the methods on MathVerse~\cite{mathverse} benchmark. The line represents the performance change of problem sets with different response lengths after applying FVPE.}

\label{fig:ab_len}
\end{figure}

\noindent \textbf{The frequency of adjusting visual position embeddings.} As the autoregressive decoding progresses step by step, the most active way of adjusting the position of visual tokens could be moving their position forward by $1$ in every decoding iteration, which will maintain a constant distance $\gamma$ between visual tokens and the current token position in the whole generation process. Here we explore the frequency of adjusting the position in every $k$ steps by an increase of $k$. This operation also enables visual tokens to periodically catch up with the continuously advancing decoding end. As shown in \reftbl{ab_freq}, the performance of FVPE is directly correlated with the frequency of floating of the visual position embeddings, with higher frequencies for better results. Updating at every decoding step gives the highest accuracy among the schedules tested.

\noindent \textbf{The position margin between visual tokens and the current query token.} The margin parameter $\gamma$ is used to control the closeness of the position of visual tokens and the current query token. We introduce this hyperparameter to ensure that the positional adjustment of visual tokens does not significantly disrupt model distribution, thereby preserving the coherence of the natural language output. Here we examine the value of the margin parameter $\gamma$ in \reftbl{ab_gap}. $\gamma = 1$ means we move the position embedding for the last visual token to the position right before the current predicting position $i$. An overlarge $\gamma$ means a low condition of the visual tokens. We choose the $\gamma = 5$ for a balanced value.

\subsubsection{Influence of the Length of the Sequence}

FVPE is designed to strengthen the conditioning of visual tokens during the generation of long textual sequences, where the distance between visual and textual tokens increases significantly. Therefore, it is essential to examine the impact of FVPE under varying generation lengths.

We analyzed the distribution of output token numbers in long-form reasoning tasks. As illustrated in \reffig{ab_len}, the output length exhibits a long-tailed distribution, with a small proportion of challenging questions requiring responses of more than 500 tokens, and in some cases extending up to 1200 tokens. After applying FVPE, a slight increase in response length is observed. We attribute this to the enhanced conditioning of visual tokens provided by FVPE, which promotes additional reflection steps on the image content.
Furthermore, the trend in accuracy improvement shows a slight upward tendency as the response length increases. This indicates that FVPE effectively enhances visually-grounded reasoning processes, particularly for more difficult questions that necessitate repeated examination of visual details and extended reasoning paths to arrive at a reliable answer.

\subsection{Computational Complexity}

A reasonable estimate of the computational cost for one forward pass of a model is approximately twice the number of model parameters. For instance, a 7-billion-parameter model would require around 14 GFLOPs per autoregressive step. When applying FVPE to $n$ image tokens of dimensionality $d$, the computational cost amounts to $2nd$ FLOPs. For a typical configuration with $n = 1000$ tokens and $d = 3584$ (covering 128 dimensions per head across 12 attention heads), this results in approximately 7 MFLOPs. This represents about 0.05\% of the total computational load of the LVLM, which is considered negligible.

\section{Conclusion}

Our results suggest that the growing positional gap between visual tokens and the decoding query contributes to visual forgetting in LVLMs. We introduced Floating Visual Position Embeddings (FVPE), a simple yet effective inference-time strategy that dynamically repositions visual tokens to maintain their proximity to the generation head, ensuring persistent visual grounding.
As a training-free, plug-and-play method, FVPE can be easily integrated into existing LVLMs. In our experiments, FVPE reduces visual hallucinations and improves accuracy on several tasks that require long, visually grounded responses. FVPE offers a practical and computationally efficient solution to improve the reliability of vision-language models.

FVPE offers more gains in long-form generation tasks where attention decay is significant, but only marginal improvement in short answer tasks like yes/no questions. While generally applicable without retraining, its benefits are limited by pretrained models' bias toward fixed visual positions. Specifically, models usually perform better when images appear at the beginning of the instruction.
By training models to be robust to the location of visual tokens, more fundamental improvements in visually-grounded generation may be achieved. FVPE serves as a plug-and-play enhancement that largely preserves base model capabilities. Future work will explore better multimodal position embedding design.

\bibliographystyle{splncs04}
\bibliography{main}
\clearpage
\appendix
\renewcommand{\thesection}{Appendix~\Alph{section}}
\renewcommand{\thesubsection}{\Alph{section}.\arabic{subsection}}
\setlength{\intextsep}{8pt plus 2pt minus 2pt}
\setlength{\textfloatsep}{10pt plus 2pt minus 2pt}
\captionsetup{hypcap=false}
\raggedbottom
\section{Visual Positions During Decoding}
\label{sec:app_positions}
For a query at position $i$, all visual positions shift by $\Delta(i)=i-\gamma-m$.
The last visual token moves from $m$ to $i-\gamma$, preserving the offsets
within the image. Visual and text tokens can share a position index while
occupying distinct KV-cache entries. The default margin, $\gamma=5$, gave
the highest MathVista accuracy among the five values in \reftbl{ab_gap}.

For a fixed query in one head, shifting visual keys changes their logits and the
softmax denominator. Two cached text keys with logits $s_a$ and $s_b$ retain
their attention-weight ratio, $\alpha_a/\alpha_b=\exp(s_a-s_b)$. The total
attention assigned to text can change, as can hidden states in later layers
and decoding steps. Text-only inputs have no visual keys to shift.

\section{Additional Benchmark Results}
\label{sec:app_benchmarks}
Across the six models in \reftbl{fvpe_broader}, FVPE improves scores on MMMU,
RealWorldQA, and InfoVQA for every model. On MMStar, Qwen2.5-VL-7B gains 1.9 points, while both InternVL3.5 models score lower. For R1-VL-7B and Mulberry-7B, which were fine-tuned for long-form
reasoning, accuracy increases on all three benchmarks in \reftbl{expert_reasoning}.

\par\addvspace{7pt}\noindent\begin{minipage}{\linewidth}
    \centering\small
    \setlength{\tabcolsep}{2pt}
    \captionof{table}{
    Benchmark scores with and without FVPE.
    }

    \resizebox{1.0\linewidth}{!}
    {\begin{tabular}{l ccccccc}
    \toprule
    \textbf{Methods} & MMMU & MMBench & MMStar & OCRBenchV2 & RealWorldQA & InfoVQA & ChartQA \\
    \midrule

    Qwen2.5-VL-7B~\cite{qwen25vl} & 58.6 & 77.3 & 63.9 & 56.3 & 68.5 & 82.6 & 87.3 \\
    \quad + FVPE & 59.2 & 78.5 & 65.8 & 55.4 & 69.5 & 84.2 & 88.7 \\
    Qwen2.5-VL-72B~\cite{qwen25vl} & 70.2 & 85.6 & 70.8 & 61.5 & 75.7 & 87.3 & 89.5 \\
    \quad + FVPE & 72.2 & 87.4 & 70.3 & 63.4 & 76.2 & 88.2 & 88.7 \\ \hline

    Qwen3-VL-8B~\cite{qwen3vl}   & 69.6 & 84.7 & 70.9 & 65.4 & 71.5 & 83.1 & 89.7 \\
    \quad + FVPE   & 70.9 & 84.3 & 69.1 & 66.9 & 73.5 & 84.4 & 89.2 \\
    Qwen3-VL-30B-A3B~\cite{qwen3vl}   & 74.2 & 86.1 & 71.7 & 63.2 & 73.7 & 81.8 & 86.8 \\
    \quad + FVPE   & 74.7 & 87.3 & 72.2 & 62.5 & 75.2 & 83.2 & 87.7 \\ \hline

    InternVL3.5-8B~\cite{internvl3_5}  & 72.7 & 78.4 & 69.5 & 56.3 & 67.1 & 77.8 & 86.2 \\
    \quad + FVPE & 73.3 & 79.1 & 68.5 & 55.9 & 67.5 & 78.5 & 87.3   \\
    InternVL3.5-30B-A3B~\cite{internvl3_5}  & 75.2 & 84.8 & 71.7 & 58.6 & 71.3 & 81.7 & 86.6 \\
    \quad + FVPE  & 76.5 & 85.6 & 70.8 & 59.9 & 72.2 & 83.3 & 86.0  \\

    \bottomrule
    \end{tabular}}

    \label{tab:fvpe_broader}
\end{minipage}\par\addvspace{7pt}

\par\addvspace{7pt}\noindent\begin{minipage}{\linewidth}
    \centering\small
    \setlength{\tabcolsep}{2pt}
    \captionof{table}{
    Reasoning accuracy for two models fine-tuned from Qwen2-VL-7B.
    }

    {\begin{tabular}{l ccc}
    \toprule
    Methods & MathVista & MMStar & MathVerse  \\
    \midrule
    Qwen2-VL-7B~\cite{qwen2vl} & 60.9 & 60.7 & 39.1 \\
    R1-VL-7B~\cite{r1vl} & 63.5 & 60.0 & 40.0 \\
    R1-VL-7B \textbf{+FVPE} & 64.2 & 61.5 & 41.9 \\
    Mulberry-7B~\cite{mulberry} & 63.1 & 61.3 & 39.7 \\
    Mulberry-7B \textbf{+FVPE} & 64.7 & 62.2 & 41.5 \\

    \bottomrule
    \end{tabular}}

    \label{tab:expert_reasoning}
\end{minipage}\par\addvspace{7pt}

\clearpage
\subsection{Hallucination and Response Perplexity}
\label{sec:app_hallucination}
On MMHal-Bench, all three methods reduce the hallucination rate relative to
Qwen2.5-VL-7B (\reftbl{decoding_comparison}). Their effects on the other
metrics differ. FVPE raises the mean MMHal-Bench score from 1.82 to 1.87
and POPE F1 from 87.6 to 88.4. Both scores decrease under VCD and TVC.

\par\addvspace{7pt}\noindent\begin{minipage}{\linewidth}
\centering\small
\captionof{table}{Hallucination metrics for Qwen2.5-VL-7B.}
\label{tab:decoding_comparison}
\begin{tabular}{lccc}
\toprule
 & \multicolumn{2}{c}{MMHal-Bench} & POPE \\
\cmidrule(lr){2-3}\cmidrule(lr){4-4}
Method & Hallucination rate (\%) $\downarrow$ & Score $\uparrow$ & F1 $\uparrow$ \\
\midrule
Base model & 74.8 & 1.82 & 87.6 \\
+ VCD~\cite{vcd} & 71.3 & 1.68 & 87.3 \\
+ TVC~\cite{tvc} & 73.5 & 1.76 & 86.5 \\
+ FVPE & \textbf{70.8} & \textbf{1.87} & \textbf{88.4} \\
\bottomrule
\end{tabular}
\end{minipage}\par\addvspace{7pt}

We used Qwen3-30B-A3B to score the perplexity of responses generated by
Qwen2.5-VL-7B on image--question pairs. With FVPE, perplexity decreased
from 26.67 to 24.02 on MMHal-Bench and increased from 5.08 to 5.19 on
MathVista. These values measure the likelihood of the generated text under
the external language model.

\section{Region Selection in High-Resolution Images}
\label{sec:app_search}
Given a question-relevant region, we either supply the crop as an additional
image or apply FVPE to the corresponding patches in the original image. Both improve accuracy over the full-image
baseline (\reftbl{region_search}). Region-specific FVPE matches crop
re-input on HR-Bench 4K and scores 0.5 points higher on both
V$^*$Bench and HR-Bench 8K.

\par\addvspace{7pt}\noindent\begin{minipage}{\linewidth}
\centering\small
\captionof{table}{Visual search accuracy (\%) with Qwen2.5-VL-7B on
V$^*$Bench~\cite{vstar} and HR-Bench~\cite{hrbench}.}
\label{tab:region_search}
\begin{tabular}{lccc}
\toprule
Method & V$^*$Bench & HR-Bench 4K & HR-Bench 8K \\
\midrule
Full image & 78.0 & 72.1 & 68.8 \\
+ Crop re-input & 79.6 & \textbf{74.0} & 69.8 \\
+ Region-specific FVPE & \textbf{80.1} & \textbf{74.0} & \textbf{70.3} \\
\bottomrule
\end{tabular}
\end{minipage}\par\addvspace{7pt}

On the full TreeBench test set, Qwen2.5-VL-7B took approximately 19 minutes
with region-specific FVPE and 26 minutes with crop re-input. Crops were
prepared offline, so the latter time excludes crop extraction.

\end{document}